\documentclass{article}
\PassOptionsToPackage{numbers,sort&compress}{natbib}
\usepackage[preprint]{neurips_2026}
\usepackage[T1]{fontenc}
\usepackage{microtype}
\usepackage{amsmath,amssymb,graphicx,xcolor,booktabs,xurl,tikz,enumitem,caption}
\usepackage[hidelinks]{hyperref}
\usetikzlibrary{arrows.meta,positioning,fit,backgrounds,shadows}

\definecolor{method}{HTML}{0F4D92}
\definecolor{baseline}{HTML}{B64342}

\title{Financial Forecasting from Documents\\ Under a Fixed Inference Budget}
\author{Sebastian B\"ohler\\
University of T\"ubingen\\
\texttt{s.boehler@student.uni-tuebingen.de}}

\begin{document}
\maketitle

\begin{abstract}
This report describes our system for Track~4 of the Agenthon 2026 forecasting competition, where we
placed 2nd of 63 teams. For each company or economic series in a question, the agent has to predict
a value, give a 90\% interval and quote the documents it uses as evidence. All teams are provided
with the same language model and budget. Our agent asks the model the same
question several times and combines the answers in code: the median for the point forecast, a vote
for labels, and the spread of the answers, widened by a fixed factor, for the interval. Quotes are
only kept if they appear word for word in the documents. On ten public practice questions, the
official scores of our submission are above the organizers' naive rule on nine and at the naive
level on one. In fresh runs on these questions, which we also used for tuning, pooling lowers the
interval score (lower is better) by 27\% compared to a single answer. Widening raises the share of
outcomes inside the 90\% intervals from 56\% to 77\% and lowers the interval score by 9\% when the
factor is chosen without the question being scored. It cannot fix a point forecast that is far off,
as for yield changes after the July 2022 FOMC meeting.
\end{abstract}

\section{Introduction}
\label{sec:intro}

The work of financial analysts is to turn documents into numbers: next quarter's earnings from a
company's recent filing, next month's inflation from the latest price report. Such a forecast
reports three parts: the forecasted number, an expected range (a confidence interval) and the
source it is based on. Large language models could take over parts of this work, but they have
known limitations. They are overconfident: they overestimate their confidence in answers
\cite{xiong}, and intervals they state as 90\% contain the true value in fewer than 90\% of cases
\cite{fermieval,quantsight}. In addition, the sources they cite do not always contain what is
claimed \cite{alce}.

Track~4 of Agenthon 2026 \cite{competition,guide} requires all three parts. For each question, the
agent is provided with a table of companies or economic series and the documents published up to
a cutoff date. For every row, it has to return a point forecast, a label or rank, a
90\% interval and verbatim quotes as evidence. All teams are provided with the same
organizer-hosted model under the same budget, so score differences reflect differences in
approaches, not different model choices. For example, one question asks for the October 2024
change of eleven CPI components, such as gasoline.

\begin{samepage}
We placed 2nd of 63 with a final score of 0.4857, 0.0035 behind the winner. This report describes
the submitted system and measures what each part contributes. We contribute:
\begin{enumerate}[leftmargin=1.4em,itemsep=0pt,topsep=2pt]
  \item a description of the agent, in which the model proposes and code decides (\S\ref{sec:system});
  \item an ablation showing that, of the parts we tested, pooling repeated answers gives the largest gain (\S\ref{sec:ablation});
  \item a calibration analysis: widening raises the share of outcomes inside the 90\% intervals from 56\% to 77\%, and most remaining misses (27 of 37) come from point forecasts that are far off (\S\ref{sec:calibration}).
\end{enumerate}
\end{samepage}

\section{Task and scoring}
\label{sec:task}

Each question (called a \emph{unit} by the organizers) consists of a prompt, an entity table and a
cutoff date. The documents include company filings, statements of the Federal Reserve's
rate-setting committee (FOMC), Treasury auction results, weekly futures positioning reports (CFTC
Commitments of Traders) and historical data vintages from ALFRED. There are three types of
questions: regression, where the agent predicts a number such as the bid-to-cover ratio of a
Treasury auction; classification, for example whether earnings per share (EPS) rise year over year;
and ranking. For each entity, the agent returns a point forecast or label, a 90\% interval and
quotes with character offsets into a document. It can also add up to three short reasons per
question. The model is Nemotron 3 Super, with a limit of 25 calls and 600 seconds per question.
Our agent uses at most 24 calls and keeps one in reserve.

All scores are measured against a naive rule for each question, usually the last observed value
or ``no change''. The organizers publish only the rule for regression, so the naive values in
Table~\ref{tab:perquestion} are our own version unless marked. For regression, the point quality is
$q = \mathrm{MAE}_{\text{naive}}/(\mathrm{MAE}_{\text{naive}}+\mathrm{MAE})$. It is $0.5$ when the
forecast is as good as the naive rule and approaches $1$ for a perfect forecast. For labels and
rankings, the accuracy or the rank correlation (rescaled to $[0,1]$) is mapped linearly so that $0$
stays $0$, the naive rule scores $0.5$ and a perfect answer scores $1$. Intervals are scored with the interval score \cite{gneiting}:
\begin{equation*}
\mathrm{IS}_\alpha(l,u;y) = (u-l) + \tfrac{2}{\alpha}(l-y)\,\mathbb{1}[y<l] + \tfrac{2}{\alpha}(y-u)\,\mathbb{1}[y>u],\qquad \alpha=0.1.
\end{equation*}
In words: you always pay the width of the interval, and if the outcome falls outside, you pay
twenty times the distance to the interval on top. So narrow intervals pay off, but only if they are
right. The interval quality is anchored in the same way as the point quality,
$q_{\text{interval}} = \mathrm{IS}_{\text{naive}}/(\mathrm{IS}_{\text{naive}}+\mathrm{IS})$. The
score of a question is $0.7\,q + 0.3\min(q_{\text{interval}}, \max(0.5, q))$ (only $q$ for pure
label questions), so a good interval cannot make up for a bad point forecast. Each quote that the
organizers' checks find false, for example because the cited passage contradicts it, costs a share
of the question score. The final leaderboard shows
$-0.27 + 1.27$ times the mean question score plus $0.25$ times a grade for the reasons. This grade
was not published, so we cannot convert our 0.4857 back to the question scale: without the reasons
term it would be 0.595, with a reasons grade of 0.5 about 0.50, which is the naive level.

\section{System}
\label{sec:system}

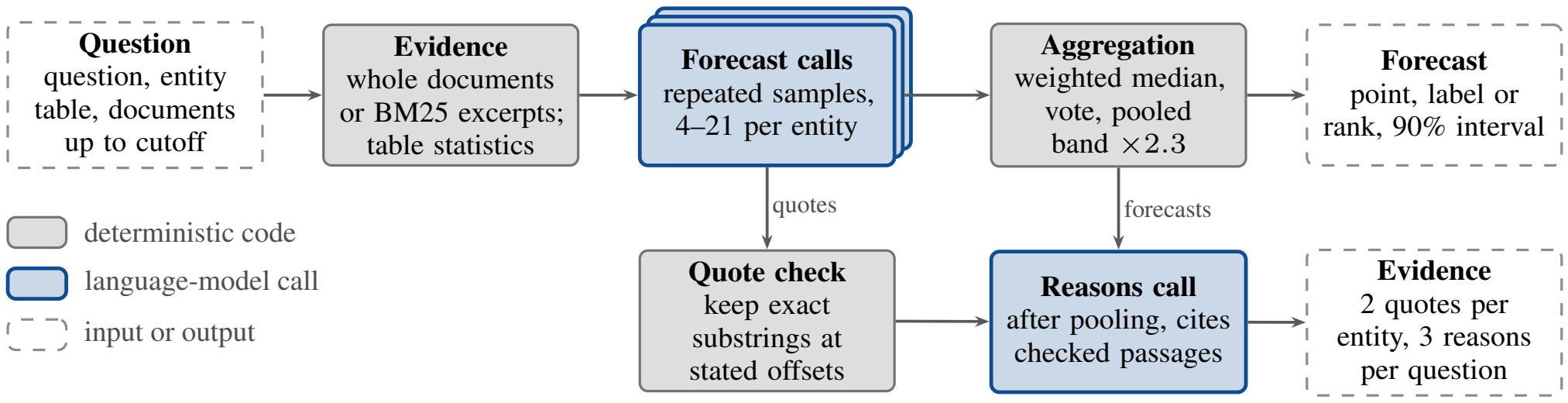
\begin{figure}[h]
\centering
\begin{tikzpicture}[
  font=\scriptsize,
  node distance=7mm and 5mm,
  box/.style={rounded corners=2pt, align=center, inner sep=2.5pt, minimum height=12mm, text width=20mm},
  code/.style={box, draw=black!55, fill=black!13, line width=0.6pt},
  llm/.style={box, draw=method, fill=method!22, line width=0.9pt},
  io/.style={box, draw=black!45, dashed, fill=white, line width=0.6pt},
  arr/.style={-{Stealth[length=3.5pt]}, line width=0.7pt, draw=black!65},
  lab/.style={font=\tiny, text=black!70, inner sep=1pt},
]
\node[io] (in) {\textbf{Question}\\ question, entity table, documents up to cutoff};
\node[code, right=of in] (ev) {\textbf{Evidence}\\ whole documents or BM25 excerpts; table statistics};
\node[llm, right=of ev, double copy shadow={shadow xshift=2pt, shadow yshift=2pt, draw=method, fill=method!22}]
  (fc) {\textbf{Forecast calls}\\ repeated samples, 4--21 per entity};
\node[code, right=of fc, xshift=3mm] (agg) {\textbf{Aggregation}\\ weighted median, vote, pooled band $\times 2.3$};
\node[io, right=of agg] (ans) {\textbf{Forecast}\\ point, label or rank, 90\% interval};
\node[code, below=of fc] (qc) {\textbf{Quote check}\\ keep exact substrings at stated offsets};
\node[llm, below=of agg] (rs) {\textbf{Reasons call}\\ after pooling, cites checked passages};
\node[io, below=of ans] (cl) {\textbf{Evidence}\\ 2 quotes per entity, 3 reasons per question};

\draw[arr] (in) -- (ev);
\draw[arr] (ev) -- (fc);
\draw[arr] ([xshift=2pt]fc.east) -- (agg);
\draw[arr] (agg) -- (ans);
\draw[arr] (fc) -- node[lab, right] {quotes} (qc);
\draw[arr] (agg) -- node[lab, right] {forecasts} (rs);
\draw[arr] (qc) -- (rs);
\draw[arr] (rs) -- (cl);

\node[code, text width=, minimum height=2.6mm, minimum width=5mm, inner sep=0pt, below=4mm of in.south west, anchor=north west] (l1) {};
\node[lab, right=1mm of l1, font=\scriptsize] (t1) {deterministic code};
\node[llm, text width=, minimum height=2.6mm, minimum width=5mm, inner sep=0pt, below=1.5mm of l1] (l2) {};
\node[lab, right=1mm of l2, font=\scriptsize] {language-model call};
\node[io, text width=, minimum height=2.6mm, minimum width=5mm, inner sep=0pt, below=1.5mm of l2] (l3) {};
\node[lab, right=1mm of l3, font=\scriptsize] {input or output};
\end{tikzpicture}
\caption{The agent on one question. The model proposes values and quotes; code turns the
proposals into one forecast and keeps only quotes found verbatim in the documents. Budget per
question: 25 model calls, 600 seconds.}
\label{fig:pipeline}
\end{figure}

Our approach is that the model proposes and code decides (Fig.~\ref{fig:pipeline}). The model
reads the documents and suggests values and quotes. Python code then selects the evidence, combines
the repeated answers into one forecast and checks every quote. We do not fine-tune anything.

\paragraph{Evidence and sampling.}
If all documents of a question fit into 110{,}000 characters, the model sees them in full.
Otherwise, each entity gets up to 44{,}000 characters of excerpts, selected by BM25 keyword search
\cite{bm25}. In addition, code summarises every numeric table: the last value, recent changes and
the spread a random walk would produce over the forecast horizon. The prompt gives the naive value
as a starting point. For growth targets, it asks for the level first, and code then computes the
growth from it. We send the same prompts repeatedly, first at temperature 0 and then at 0.7, as
long as time and budget allow. If the documents fit in full, one prompt covers all entities, and
each entity collects 16 to 21 answers on average. Otherwise, the prompts cover single entities or
small groups, and each entity collects 4 to 8.

\begin{figure}[tb]
\centering
\includegraphics[width=\linewidth]{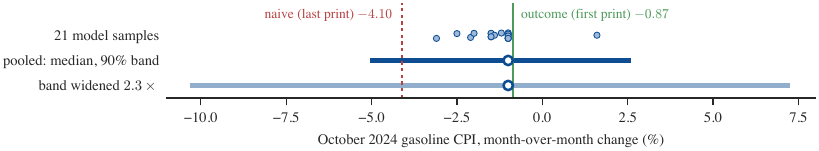}
\caption{One entity from the CPI question. The model, reading lower but still falling pump prices,
proposed values around $-1\%$, while the last print was $-4.1\%$. The first print was $-0.87\%$.}
\label{fig:example}
\end{figure}

\paragraph{Aggregation.}
For each entity, code takes the weighted median of the proposed points and the majority vote of the
labels. For the interval, we read each answer's interval as a distribution. Answers whose centre
lies outside the median interval by more than its width are dropped, and the pooled interval is
the 5--95\% range of the mixture of the remaining ones. This is the numeric counterpart of
self-consistency \cite{selfconsistency}. The pooled interval $[l,u]$ is then made at least as wide
as the random-walk spread and widened around the point forecast $p$ by one fixed factor $m=2.3$,
to $[\,p-m(p-l),\; p+m(u-p)\,]$ (\S\ref{sec:calibration}). Intervals on probabilities (credit
events) are not widened. On three questions, rules replace the model's label. For macro revisions,
the label is the majority direction of past revisions. For credit events, the model sees all
companies at once and states how many it expects to have an event; the label then goes to that
many companies with the highest probability. For post-earnings reactions, the label is the one
whose threshold range is most probable. Fig.~\ref{fig:example} shows the result for one entity.

\paragraph{Quotes and reasons.}
Code searches each quote the model proposes in its document, after normalising whitespace and
Unicode forms. If the quote is found, we output the original passage with its exact offsets;
otherwise, the quote is dropped. This way, every submitted quote is a real substring of a document.
However, this does not guarantee that the quote supports the forecast. After the forecast is fixed,
up to three calls, two at a time, write the reasons, and the most complete reply is kept. A scheduler keeps eight calls
running at the same time. If an entity gets no answer at all, it falls back to its last value,
which never happened in our runs.

\section{Results}
\label{sec:results}

We report two kinds of results: the official scores of the submitted container in the development
and final rounds, and three fresh runs of the same code on the ten public practice questions. For
the fresh runs, we used the same model through OpenRouter and scored the forecasts against first
published values that we collected from the publishers. We also used the practice questions to
choose the widening factor and the label rules, so the fresh-run results are in-sample.

\label{sec:leaderboard}
In the final round, the top three of 63 teams were Salt-Lake-Agent (0.4892), our team (0.4857) and Pluto (0.4768),
within 0.013 of each other. Since only one score per team was published, we cannot tell whether
this ordering is more than noise.

\subsection{Against the naive rule}
\label{sec:perquestion}

In the official development scores, the submitted container is above 0.5 (the naive level) on nine
of the ten practice questions and at 0.498 on the tenth, Treasury auction demand
(Table~\ref{tab:perquestion}). The mean is 0.65. The highest scores are on EPS direction,
post-earnings reactions, futures positioning and credit events (0.75--0.86) and on CPI components
(0.62, Fig.~\ref{fig:example}). Bank EPS growth, macro revisions and both FOMC questions are within
0.09 of naive. In our fresh runs, the forecasts for
the 2024 FOMC question are worse than predicting no change (MAE 73.7 against 69.8\,bp). On credit
events, the fresh runs get 5.7 of 8 correct on average, which is below the naive 6 of 8, while the
submitted container scored 7 of 8.

\begin{table}[tb]
\centering
\small
\caption{The ten practice questions. \emph{Official}: the organizers' score of the submitted
container, already relative to naive (0.5 = naive). \emph{Fresh runs}: our metric, mean (range)
over three runs, next to the naive rule on the same metric ($^\dagger$organizers' naive rule).}
\label{tab:perquestion}
\setlength{\tabcolsep}{4pt}
\begin{tabular}{llrcllr}
\toprule
 & & & Official & \multicolumn{3}{c}{Fresh runs} \\
\cmidrule(lr){4-4}\cmidrule(lr){5-7}
Question & Type & $n$ & score & Metric & Ours & Naive \\
\midrule
Treasury auction demand (bid-to-cover) & reg. & 7 & 0.50 & MAE & 0.132 & 0.140 \\
Futures positioning change & rank & 10 & 0.76 & Spearman & 0.59 (0.25--0.78) & 0.32 \\
CPI components, MoM \% & reg. & 11 & 0.62 & MAE & 0.62 (0.61--0.63) & 1.07 \\
Credit event within 12 months & class. & 8 & 0.75 & accuracy & 0.71 (0.62--0.75) & 0.75$^\dagger$ \\
Bank EPS growth, YoY \% & reg. & 8 & 0.56 & MAE & 9.3 (8.7--10.3) & 16.0 \\
EPS up or down, YoY & class. & 6 & 0.86 & accuracy & 1.00 & -- \\
Yield changes after FOMC 2022, bp & reg. & 6 & 0.54 & MAE & 81.7 (81.5--81.9) & 96.0 \\
Yield changes after FOMC 2024, bp & reg. & 6 & 0.51 & MAE & 73.7 (72.6--74.5) & 69.8 \\
Macro revision direction & class. & 12 & 0.58 & accuracy & 0.58 & 0.50$^\dagger$ \\
Post-earnings reaction & class. & 3 & 0.79 & accuracy & 0.78 (0.67--1.00) & 0.00 \\
\bottomrule
\end{tabular}
\end{table}

\subsection{What each part contributes}
\label{sec:ablation}

We re-scored the logged model answers of the three fresh
runs with parts of the system removed. Pooling has the largest effect. Compared to the average
single answer, it lowers the interval score by 27\% (geometric mean; lower on all nine numeric
questions, by 4 to 77\%, median 12\%) and the absolute error by 9\% (lower on six of nine). Much of
the average comes from futures positioning; without it, the reductions are 15\% and 3\%.

With four answers, the interval score is on average already within 6\% of its value with nine. We see two reasons for the gain: the pooled
interval gets wider where the answers disagree, and the median is not moved by single outlying
answers.

On the three questions with a label rule, replacing the model's vote raises the accuracy in the
fresh runs from 0.39 to 0.58 for the direction of data revisions, from 0.62 to 0.71 for credit
events and from 0.67 to 0.78 for post-earnings reactions. Since each rule only concerns a single
question, these results are case studies, not general evidence. For bank EPS growth, computing the
growth in code from the predicted level and dropping implausible growth answers lowers the mean
absolute error of the growth forecast from 19.4 to 9.3 percentage points.

\subsection{Interval calibration}
\label{sec:calibration}

\begin{figure}[t]
\centering
\includegraphics[width=\linewidth]{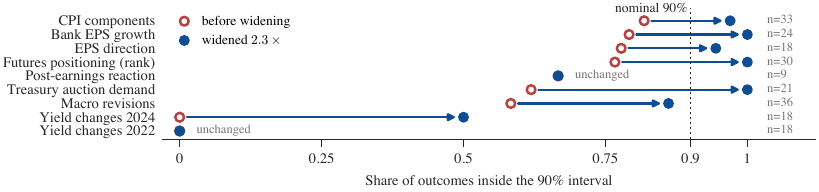}
\caption{Share of outcomes inside the 90\% interval, before and after widening (in-sample). $n$
counts entities times three runs; the runs give similar answers, so these are not independent.}
\label{fig:coverage}
\end{figure}

After pooling and the random-walk floor, but before widening, our 90\% intervals contain the
outcome in only 56\% of cases on average across
questions (Fig.~\ref{fig:coverage}). This is consistent with the interval overconfidence reported
for other models \cite{fermieval,quantsight}.

We chose the factor $m=2.3$ before the fresh runs, using a rule we fixed in advance: on earlier
runs, take the factor that minimises the mean log interval score over the seven practice questions
whose first published values are documented. Applied to the fresh runs, the same rule gives 1.8
(2.0 over all nine questions). Widening raises the average coverage to 77\% and lowers the interval
score by 20\% (geometric mean; lower on six of nine questions). If the factor for each question is
chosen only on the other questions, the reduction is 9\% (lower on seven of nine). Most of the gain
comes from the two FOMC questions. Without them, the reduction is 3\%, and widening is worse on
three of seven: auction demand, bank EPS and futures positioning. There, the intervals before
widening already contained 62 to 79\% of the outcomes and the misses were small, so the extra width
costs more than the penalties it saves. On the 2022 FOMC question, widening halves the interval
score, but no outcome falls inside: yields rose by 57 to 113 basis points, while the forecasts were
5 to 25. This is a failure of the point forecast, which widening cannot fix.

\subsection{Quotes and a failure case}
\label{sec:failures}

The organizers mark a quote as false if, for example, its cited passage contradicts it or it
contains a figure the passage does not carry \cite{guide}. Since our quotes are the cited passages
themselves, they pass these checks by design. However, a real quote is not
necessarily a relevant one. We randomly drew 30 of the 154 quotes from one run and had an LLM
(Claude) rate whether each quote supports its forecast. Half of them (15/30, 95\% interval 0.33--0.67) give evidence that
relates to the forecast, such as the entity's latest print or past revisions. Thirteen are generic:
table headers, boilerplate from filings or commentary that is reused across entities. Two point
against the forecast. One of them shows Yellow Corp.\ with \$6.7 million of borrowing headroom next
to a forecast of no credit event; Yellow filed for bankruptcy that August. Also, a real and relevant
quote can still come with a wrong forecast. For JPMorgan in Q3 2024, the model extrapolated the
previous quarter's 29\% EPS growth, which included a one-time gain from Visa shares. The first
print was $+0.9\%$.

\section{Related work and limitations}
\label{sec:related}

LLM forecasting with retrieval has come close to human crowd accuracy on binary questions from
forecasting platforms \cite{halawi}, but expert forecasters are still ahead on dynamic benchmarks
\cite{forecastbench}. Ensembles of different models can also match human crowds
\cite{siliconcrowd}. Our approach is different: we sample one model repeatedly on a fixed set of
documents. For overconfident intervals \cite{fermieval,quantsight}, we widen every interval by one
fixed factor ($m=2.3$, \S\ref{sec:system}) and show where this breaks. Work on citations
\cite{alce} asks whether a source supports a claim; we only make sure that the quoted passage
exists.

\paragraph{Limitations.}
(1) The practice results are in-sample. (2) The fresh runs used the model through OpenRouter
instead of the organizers' endpoint, so their scores can differ from the official ones. (3) The
organizers retired the practice questions because their outcomes may be in the model's training
data. (4) Each question has only three to twelve entities, so the per-question numbers are noisy.

\paragraph{Code and data.}
Our repository \cite{artifact} contains the submitted container \texttt{vector-rc23-629bc4c}, its
source code and, following the agent-native research artifact approach \cite{liu2026ara}, the
experiment lineage with discarded options and failed runs. It also holds the practice outcomes with
their sources, the three fresh runs with every model call, and the scripts behind each number in
\S\ref{sec:results}. We used coding assistants.

\footnotesize\setlength{\bibsep}{0.5pt plus 0.5pt}
\bibliographystyle{plainnat}
\bibliography{references}

\end{document}